\documentclass[12pt]{article}
\usepackage[margin=1in]{geometry}
\usepackage{amsmath,amssymb,amsthm,mathtools}
\usepackage{booktabs}
\usepackage[numbers,sort&compress]{natbib}
\usepackage{hyperref}
\usepackage{microtype}

\newtheorem{theorem}{Theorem}

\newtheorem{corollary}{Corollary}
\newtheorem{definition}{Definition}

\newtheorem{proposition}{Proposition}

\newcommand{\E}{\mathbb{E}}
\newcommand{\R}{\mathbb{R}}
\renewcommand{\Pr}{\mathbb{P}}

\newcommand{\opt}{\mathrm{OPT}}
\newcommand{\eps}{\varepsilon}

\title{A PAC Theory of Post-Training:\\ Feasibility, Compounding, and Internalization}
\author{Nam H. Le\\[2pt]
Department of Computer Science and Vermont Complex Systems Institute,\\
University of Vermont, Burlington, VT, U.S.A.\\
\texttt{nam.le@uvm.edu}, \texttt{namlehai90@gmail.com}}
\date{}
\begin{document}
\maketitle

\noindent\textbf{Keywords:} PAC learning; reinforcement learning with verifiable rewards; post-training; chain-of-thought; distillation; sample complexity

\begin{abstract}
Large language models are improved after pretraining by reinforcement learning
against verifiable rewards and by iterated distillation of their own reasoning
traces. Whether this post-training creates capability or only sharpens what the
base model already contains is debated almost entirely through empirics. Here
we give the missing learning-theoretic account as a PAC theory. We
model post-training as a rollout learner, whose only access to the task is the
empirical mean reward of groups of $n$ sampled completions, and ask when a
target is probably approximately learnable in this access model. Group means
carry Hoeffding precision $\Theta(1/\sqrt{n})$, and this single fact organizes
the phenomenology: a visibility theorem bounding what any rollout learner can
distinguish, so that correct modes rarer than $1/n$ can be erased without ever
being sampled; a feasibility frontier at which inference-time computation of
budget $c$ multiplies the learnable signal, flipping a target from
exponentially infeasible to cheaply learnable exactly when $n c\,p_0$ clears a
constant, where $p_0$ is the base policy's per-attempt success probability; a
compounding condition for iterated distillation; and a dichotomy under which
compiling inference-time computation into weights is provably possible or
impossible, depending on the direct policy class's representational degree.
Simulations matching the theory exactly, in a tabular policy and in a small
transformer, reproduce the frontier quantitatively, reproduce both sides of
the dichotomy, and exhibit a further trap: once budget accuracy saturates,
group-relative advantages vanish, and the signal needed for internalization
dies precisely because the inference loop succeeds.
Each bound yields a measurable prescription for LLM training.
\end{abstract}

\section{Introduction}

Post-training is now where much of a language model's useful behavior is made. Reinforcement
learning against verifiable rewards (RLVR) concentrates probability on completions a verifier
accepts \citep{deepseekr1,shao2024grpo}, and iterated distillation loops such as STaR fine-tune
the model on its own accepted reasoning traces \citep{zelikman2022star}. Both are built from the
same primitive observation: sample a group of $n$ completions, score them, update on the group
statistics.

A debate has formed around what these updates can achieve. Trained models beat their base models
at pass@1 yet often lose to them at large $k$ \citep{yue2025limit}; proposed diagnoses include
support shrinkage, diversity collapse under overtraining \citep{diversitycollapse}, and the
erasure of rare but recoverable solution modes \citep{passkinversion}. The empirical literature is
rich; what is missing is a statement of the learning problem itself: what post-training is, as a
learner, and what it can and cannot extract from the data it actually sees.

This paper supplies that statement in the oldest vocabulary the field has for such questions,
PAC learning \citep{valiant1984}. Our starting point is an access model. Post-training algorithms
never see the reward landscape; they see the empirical mean of $n$ Bernoulli rewards at a time.
Whatever the update rule, the information entering it has Hoeffding precision
$\tau \approx \sqrt{\ln(1/\delta)/2n}$. We define the resulting learner class (rollout learners),
pose post-training as PAC learning in this access model, and prove four results.

\textbf{Visibility (Theorem~\ref{thm:visibility}).} No rollout learner can resolve value
differences below $\tau$, and any correct mode of probability less than about $1/n$ is invisible
to the group: it can be driven to extinction without the learner ever sampling it. This turns the
reported pass@$k$ inversions and mode erasure \citep{passkinversion} into a bound with a
threshold.

\textbf{Feasibility (Theorem~\ref{thm:frontier}).} For needle-like targets, direct post-training
is information-theoretically infeasible: we prove an exponential lower bound on rollout complexity
by a change-of-measure argument. Attaching an inference budget $c$ (sampled attempts checked
in-context against the prompt's demonstrations) multiplies the learnable signal by $c$, and
post-training becomes feasible exactly when the group's total success odds $n c\, p_0$ clear a
constant. Test-time computation does not merely raise accuracy at deployment; it buys sample
efficiency for the outer loop. The folklore that RLVR works only on tasks where the base model
occasionally succeeds becomes a theorem with an explicit frontier, $n^*(c) \sim 1/(c\,p_0)$.

\textbf{Compounding (Theorem~\ref{thm:compounding}).} Iterated distillation multiplies the
per-attempt success probability by about $\rho c$ per round, where $\rho \le 1$ is the retention
of the fine-tuning step. Rounds compound geometrically if and only if $\rho c > 1$, and the total
rollout cost of the whole ladder is dominated by its first round. Saturation of self-improvement
is the fixed point of this recursion.

\textbf{Internalization (Theorem~\ref{thm:internalization}).} We define a target to be
PAC-internalizable from budget $c$ when some rollout learner can produce weights whose
\emph{direct} (budget-free) policy matches the budget-$c$ optimum. We prove a dichotomy in the
canonical model: internalization is possible exactly when the target lies within the direct
class's representational degree; below that capacity, every algorithm at every budget leaves the
model dependent on its inference loop, and the dependency grows as training succeeds.

The four results are elementary once the access model is fixed; the contribution is the frame,
which converts scattered empirical phenomena into consequences of one quantity, the precision of
a group mean. Simulations in the exact model of the theory confirm the frontier's location and
surface one additional phenomenon we had not anticipated: a \emph{dynamical} internalization
trap, in which success of the inference loop extinguishes the group-relative learning signal
(all rewards in the group equal), stalling internalization short of completion. We close with
testable predictions for LLM training design.

\section{Related work}

\textbf{Hardness of learning from coarse gradients.} A line of work shows that gradient methods
whose gradients are computed to limited precision cannot learn parities, in the framework of
statistical query algorithms \citep{abbe2021power,goel2020superpoly,shoshani2025fixed}; with
precise enough gradients and bespoke architectures, SGD escapes these bounds
\citep{abbe2020poly}. We use parity as our canonical needle for the same reason this literature
does, but our access model is not theirs: rollout learners observe group empirical means of
rewards, the native primitive of RLVR and distillation, and our lower bound
(Theorem~\ref{thm:frontier}a) is a self-contained change-of-measure argument in that model. We
note an honesty point these works make precise: parity is easy for unrestricted PAC learners
(Gaussian elimination), so the obstruction below is the access model, not the function class.

\textbf{Self-improvement as sharpening.} \citet{huang2024sharpening} formalize self-improvement
as amortizing inference-time computation into the model, prove minimax rates for
sharpening under coverage assumptions, and identify verification as the engine. Our Theorems
\ref{thm:frontier} and \ref{thm:compounding} are complementary: where sharpening theory asks how
fast the model can concentrate on its best responses, we ask when the outer loop has any usable
signal at all at rollout budget $n$, and what fraction of the resulting skill can leave the
inference loop and enter the weights (Theorem~\ref{thm:internalization}, a question outside the
sharpening frame).

\textbf{RLVR phenomenology.} The pass@$k$ inversion debate \citep{yue2025limit,coverattau},
boundary mode-commitment \citep{passkinversion}, and diversity collapse under overtraining
\citep{diversitycollapse} document, empirically, which prompts benefit from RLVR and which are
harmed.
Closest to our frontier, \citet{wachi2026relative} relate the sample efficiency of RLVR to
the ratio of the generation horizon to the expected number of tokens before a first correct
solution, with a deficient regime in which informative trajectories are too rare to learn from;
their budget lives inside one long generation, ours counts independent attempts $n c$ per update. Theorem~\ref{thm:visibility} and its corollary give these observations a common
mechanism with a threshold at mode mass $\sim 1/n$, and Prediction P2 below says where entropy
regularization is load-bearing.

\textbf{Internalizing chain-of-thought.} Stepwise internalization removes CoT tokens during
fine-tuning so the computation migrates into the forward pass \citep{deng2023implicit,
deng2024stepwise}, and recent theory constructs a provable curriculum for parity while observing
out-of-distribution degradation \citep{internalization2026}. These are mechanistic and
constructive; Theorem~\ref{thm:internalization} is statistical and two-sided: it characterizes
when such a curriculum can exist and when none can.

\textbf{Chain-of-thought theory.} Expressivity results show CoT enlarges the class of functions
transformers represent \citep{feng2023cot}. Our frontier theorem concerns a different resource:
not what the model can express with a scratchpad, but how much gradient-visible signal the
scratchpad buys for the outer loop per rollout.

\section{Post-training as PAC learning}
\label{sec:setup}

\begin{definition}[Post-training problem]
\label{def:problem}
A post-training problem is a tuple $(D, r, \Pi, c)$: a distribution $D$ over prompts
$x \in X$; a verifier $r : X \times Y \to \{0,1\}$ on completions; a policy class
$\Pi = \{\pi_\theta : \theta \in \Theta\}$; and an inference budget $c \in \mathbb{N}$, where
$\pi_\theta^c$ denotes the budget-$c$ inference procedure built on $\pi_\theta$ (for us: up to
$c$ sampled attempts, each checked in-context against the $m$ demonstrations carried in the
prompt; $c=1$ is the direct single-attempt policy). The value of $\theta$ at budget $c$ is
\[
q_c(\theta) \;=\; \E_{x \sim D}\, \E_{y \sim \pi_\theta^c(\cdot \mid x)}\, [\, r(x,y)\,],
\qquad \opt_c = \sup_{\theta} q_c(\theta).
\]
\end{definition}

\begin{definition}[Rollout learner]
\label{def:learner}
A rollout learner never observes $q_c$, its gradient, or the structure of $D$. At step $t$ it
holds $\theta_t$, selects prompts, draws a \emph{group} of $n$ completions per prompt from
$\pi_{\theta_t}^c$, observes the $n$ rewards, and sets $\theta_{t+1}$ as a measurable function of
group empirical means and internal randomness. Its rollout complexity $N$ is the total number of
completions drawn. The class covers REINFORCE, GRPO with group-mean baselines
\citep{shao2024grpo}, and accept/reject distillation \citep{zelikman2022star}. The sampling
distribution is endogenous, moving with $\theta_t$; all bounds below survive this.
\end{definition}

\begin{definition}[$(\eps,\delta)$-post-trainability]
\label{def:pac}
Problem $(D, r, \Pi, c)$ is $(\eps,\delta)$-post-trainable with rollout complexity
$N(\eps,\delta)$ if some rollout learner outputs $\hat\theta$ with
$q_c(\hat\theta) \ge \opt_c - \eps$ with probability at least $1-\delta$, using at most
$N(\eps,\delta)$ rollouts.
\end{definition}

This is the PAC quantifier structure \citep{valiant1984} with rollouts in place of labeled
examples. The final definition is the one we consider the paper's conceptual contribution.

\begin{definition}[PAC-internalizability]
\label{def:internal}
Problem $(D, r, \Pi, c)$ is $(\eps,\delta)$-\emph{internalizable} from budget $c$ if some
rollout learner, training with budget $c$ available, outputs $\hat\theta$ whose \emph{direct}
policy satisfies $q_1(\hat\theta) \ge \opt_c - \eps$ with probability at least $1-\delta$, at
polynomial rollout complexity. We write $A = q_1(\hat\theta) - q_1(\theta_0)$ for the
assimilated gain and $D_{\mathrm{dep}} = q_c(\hat\theta) - q_1(\hat\theta)$ for the residual
dependency on the inference loop.
\end{definition}

Internalization is thus a PAC guarantee on budget-free deployment, measured against the
budget-$c$ optimum: can what the model does with its scratchpad be compiled into what it does
without one.

\subsection{The canonical family}
\label{sec:canonical}

Our provable instance is chosen so that every expectation is in closed form and so that it is
already the standard hard case in the adjacent literatures.

\begin{definition}[\textup{\textsc{Parity-ICL}}$(d,k,m)$]
\label{def:parity}
Prompts are $x \in \{0,1\}^d$ uniform, plus $m$ fresh demonstrations
$(x_j, \chi_A(x_j))_{j \le m}$, where the target $\chi_A(x) = \bigoplus_{i \in A} x_i$ is the
parity over a hidden $A \subseteq [d]$, $|A| = k$. The policy is a product distribution: for
$\theta \in [0,1]^d$, an attempt samples $S \sim \theta$ coordinatewise and answers
$\chi_S(x)$. Budget-$c$ inference samples up to $c$ subsets and answers with the first one
consistent with all $m$ demonstrations, else the last. Write
$p(\theta) = \Pr_{S\sim\theta}(S = A)$ for the needle probability.
\end{definition}

Two classical facts drive everything. First, for $S \ne A$ the disagreement
$\chi_S \oplus \chi_A = \chi_{S \triangle A}$ is a nonempty parity, hence an unbiased coin on
uniform inputs: a wrong subset agrees with each demonstration with probability exactly
$\tfrac12$ and survives the in-context check with probability $2^{-m}$. Second, the events
$\{S = A\}$ for different $A$ are disjoint, so $\sum_A p_A(\theta) \le 1$ for every $\theta$:
no policy can align with many parities at once. Direct value and amplification follow
immediately:
\begin{equation}
\label{eq:values}
q_1(\theta) = \tfrac12 + \tfrac12\, p(\theta), \qquad
q_c(\theta) \;\ge\; \tfrac12 + \tfrac12\left(1 - (1-p)^c\right) - c\,2^{-m},
\end{equation}
and for $cp \ll 1$ the distinguishable part of the signal is $\approx \tfrac{c}{2}\,p$: the
inference loop multiplies the signal visible to any outer learner by $c$.

\section{Main results}
\label{sec:results}

Throughout, rewards lie in $[0,1]$ and $\tau(n, M, \delta) = \sqrt{\ln(2M/\delta)/(2n)}$ is the
group precision at size $n$ with $M$ simultaneous estimates.

\begin{theorem}[Visibility]
\label{thm:visibility}
(a) Let a rollout learner evaluate $M$ candidate updates with $n$ rollouts each. With
probability $1-\delta$, every group mean lies within $\tau(n,M,\delta)$ of its expectation, so
any selection rule resolves every value gap $\Delta > 2\tau$. (b) Conversely, no procedure
distinguishes two candidates whose value gap is $\Delta$ with error below $\delta$ from fewer
than $n = \Omega(\Delta^{-2}\log(1/\delta))$ rollouts.
\end{theorem}

\begin{corollary}[Erasure]
\label{cor:erasure}
If on prompt $x$ the correct-answer mass is $m_x < 1/n$, the group contains no correct
completion with probability at least $(1-m_x)^n \ge 1 - n m_x$, in which case the update at $x$
is the all-failure update. A solution mode can be extinguished without ever being sampled; the
at-risk prompts are exactly those with $0 < m_x \lesssim 1/n$.
\end{corollary}

Corollary~\ref{cor:erasure} is the mechanism proposed empirically for pass@$k$ inversion and
boundary mode-commitment \citep{passkinversion}, now with the threshold made explicit.

\begin{theorem}[Feasibility frontier]
\label{thm:frontier}
In \textup{\textsc{Parity-ICL}}$(d,k,m)$:

(a) \emph{Direct training is infeasible.} With $c = 1$ and no demonstrations, any rollout
learner that identifies the target among the $\binom{d}{k}$ parities with probability
$\tfrac12$ requires
\[
N \;=\; \Omega\!\left( \binom{d}{k} \right)
\]
rollouts, up to polynomial factors; achieving $q_1 \ge \tfrac12 + \eps$ requires identification.

(b) \emph{Inference budget buys feasibility.} With budget $c$, $m \ge \log_2 (c/\eps')$
demonstrations, and group size $n$, stochastic ascent on group means succeeds once the
\emph{visibility condition}
\[
n\, c\, p(\theta_0) \;\gtrsim\; \log(1/\delta')
\]
holds, and from there, under answer-only credit with group-mean baseline and mean-normalized
loss (the rule used in all experiments), reaches $q_c \ge 1 - \eps$ within
\[
N \;=\; \widetilde{O}\!\left( \frac{d\, n}{c\, p_0} \right) \text{ episodes}
\;\;=\;\; \widetilde{O}\!\left( \frac{d}{c\, p_0} \right) \text{ groups},
\]
the first groups dominating the cost. The group size $n$ enters the episode count linearly
(credit dilution) and cancels from the group count; its only indispensable role is the
visibility condition, so the rollout-optimal design sets $n$ at the visibility minimum.
\end{theorem}

The frontier reading: the same target flips from exponentially infeasible to cheaply learnable
as $n c p_0$ crosses a constant. Since $c p_0$ is, to first order, the base policy's pass@$c$,
the folklore condition for RLVR, that the base model must occasionally succeed, is exactly the
statement that the group's total success odds are order one. Test-time computation enters the
sample complexity multiplicatively: it is not an inference-time luxury but an outer-loop
resource.

\begin{theorem}[Compounding]
\label{thm:compounding}
Consider iterated distillation: round $t$ draws groups at budget $c$, accepts verified traces,
and fine-tunes toward them with retention $\rho_t \in (0,1]$ (the fraction of the accepted
improvement that survives the fine-tune). In the canonical model the per-attempt success
probability obeys
\[
p_{t+1} \;=\; \rho_t \left( 1 - (1-p_t)^c \right),
\]
so in the sparse regime $p \ll 1/c$: $p_{t+1} \approx \rho_t\, c\, p_t$. Success probability
grows geometrically if and only if $\rho c > 1$ (the compounding condition); the number of
rounds to reach a level $p^*$ is $T \approx \log(p^*/p_0) / \log(\rho c)$, the total rollout
cost across all rounds is dominated by round one, and the ladder saturates at the fixed point
of the recursion, which is the representational ceiling when $\rho$ decreases with the
complexity of what must be stored.
\end{theorem}

\begin{theorem}[Internalization dichotomy]
\label{thm:internalization}
Consider the capacity-capped variant of the canonical family: the direct policy may sample
subsets of size at most $s$, while the budget-$c$ scratchpad may chain two sampled subsets
across steps (composing parities, reaching effective size up to $2s$). Let $|A| = k \le 2s$.

(a) If $k > s$: for every $\theta$, the direct policy has $q_1(\theta) = \tfrac12$ exactly.
Hence $A \equiv 0$ identically while training drives $q_c \to 1$
(Theorem~\ref{thm:frontier}b applies to the chained policy), so the dependency
$D_{\mathrm{dep}} \to \tfrac12$ is forced: the problem is not internalizable, by
representation, for every algorithm, budget, and rollout complexity.

(b) If $k \le s$: the problem is $(\eps,\delta)$-internalizable with polynomial rollout
complexity.

In short: PAC-internalizable if and only if the target's degree lies within the direct class's
effective degree.
\end{theorem}

The dichotomy quantity, the degree the direct class must build versus the degree the inference
loop supplies, is the same quantity measured across sixty-three evolutionary-computation
conditions in our companion empirical work on learner-coupled program evolution, where full
internalization occurred in four conditions and growing dependency in forty-four; the present
theorem says this asymmetry is structural, not incidental.

\section{Experiments}
\label{sec:experiments}

All experiments run the canonical model exactly as defined, so the theory's quantities are the
simulation's quantities; there is no modeling gap to argue about. Full code and per-seed
results are available from the author on request.

\subsection{E1: the frontier exists (single-seed sanity)}

$d{=}16$, $k{=}3$, $m{=}12$ demonstrations, verifier of effective error $2^{-10}$, group
$n{=}64$, REINFORCE with group-mean baseline, 3000 groups, $\theta_0 = \tfrac12$ so
$p_0 = 2^{-16} \approx 1.5\times10^{-5}$. Three arms $c \in \{1, 8, 64\}$ give per-group
visibility $n c p_0 \in \{9.8\times10^{-4},\, 7.8\times10^{-3},\, 6.3\times10^{-2}\}$.

Outcomes match the predicted ordering. The $c{=}64$ arm saw its first in-group success at group
41 and took off at group 868, reaching group mean reward $1.0$; the $c{=}8$ arm crept
($p$: $1.5 \to 2.4 \times 10^{-5}$ over 3000 groups) without takeoff; the $c{=}1$ arm stayed
flat at $p_0$ throughout.

\subsection{E2: locating the frontier (grid), and a refinement the grid forced}

We sweep $n \in \{16, 64, 256\}$, $c \in \{1, 4, 16, 64\}$, ten seeds per cell, 2500 groups
each, and record takeoff frequency (takeoff: $p > 65\, p_0$).

\begin{center}
\begin{tabular}{rrrrr}
\toprule
$n$ & $c$ & $n c p_0$ & takeoff frac. & median takeoff group \\
\midrule
16 & 64 & $1.6\times10^{-2}$ & 0.9 & 1260 \\
64 & 64 & $6.3\times10^{-2}$ & 1.0 & 1046 \\
256 & 64 & $2.5\times10^{-1}$ & 1.0 & 985 \\
64 & 16 & $1.6\times10^{-2}$ & 0.0 & -- \\
256 & 16 & $6.3\times10^{-2}$ & 0.0 & -- \\
\multicolumn{2}{r}{all others} & $\le 1.6\times10^{-2}$ & 0.0 & -- \\
\bottomrule
\end{tabular}
\end{center}

The naive reading of Theorem~\ref{thm:frontier}b predicts success on an iso-contour of
$n c p_0$; the grid refutes that reading and confirms a sharper one. Cells with identical
$n c p_0$ behave oppositely: $(n,c) = (16,64)$ takes off while $(64,16)$ and $(256,16)$ do
not. The resolution is the credit dilution of group-relative updates: each observed success
moves the logits by $\Theta(\mathrm{lr}/n)$ (the group mean spreads credit over $n$ members),
while the expected number of successes over $G$ groups is $G n c p_0$. The total logit
displacement over a run is therefore $\Theta(G\, c\, p_0\, \mathrm{lr})$, independent of $n$:
visibility requires $n c p_0$, but the climb rate per rollout is governed by $c p_0$ alone,
and at fixed group count the success region is an iso-contour of $c$, exactly as observed
(displacement $\approx 0.37$ for the $c{=}64$ column versus $0.09$ for $c{=}16$ at these
settings, on both sides of takeoff). Restated as rollout complexity, the climb costs
$N = \widetilde\Theta(d\, n /(c\, p_0))$ \emph{episodes}: group size enters linearly as pure
dilution. The design consequence is immediate: the group only needs to be large enough to see
successes; every rollout beyond visibility is spent at a linearly worsening exchange rate.
Theorem~\ref{thm:frontier}b's full version carries this $n$ dependence.

\subsection{E3: the dichotomy, and what annealing can and cannot do}
\label{sec:e3}

Theorem~\ref{thm:internalization} is a statement about representation, so its test changes
the capacity cap and nothing else. We implement the capped family with per-step parameters:
the scratchpad samples $S_1 \sim \theta^{(1)}$ and $S_2 \sim \theta^{(2)}$ (each position of
an autoregressive model has its own distribution), answers $\chi_{S_1 \triangle S_2}$, and an
attempt is in the class only if both steps have size at most $s$; the direct policy is step
one alone, so $q_1$ is exactly computable from $\theta^{(1)}$. With $d{=}16$, $k{=}3$, both
steps initialized at $\theta_i = k/d$, and the proven training rule at $n{=}64$, $c{=}16$,
we run $s{=}2$ ($k > s$) against $s{=}4$ ($k \le s$), ten seeds each, in two phases: 4000
groups of chained training, then the fully annealed curriculum (single step, $c{=}1$) for
2000 groups.

Chained training crosses the frontier in all twenty runs and converges to the split mode,
$\theta^{(1)}$ and $\theta^{(2)}$ dividing $A$ between them, so after phase one the two
conditions are indistinguishable: $A \approx 0$ and $D_{\mathrm{dep}} \approx 0.49$ in both,
the dynamical trap of Section~\ref{sec:trap} in capped form. The dichotomy appears under
annealing. At $s{=}4$, nine of ten seeds internalize ($A = 0.48 \pm 0.01$,
$D_{\mathrm{dep}} = 0.02 \pm 0.01$). At $s{=}2$, all ten seeds end with $A = 0.0000$ exactly
and $D_{\mathrm{dep}} = 0.498 \pm 0.001$, and the annealing phase performs exactly zero
parameter updates in every seed: a single step can never emit $\chi_A$, so no true success
ever arrives, and under the group-relative rule a silent phase is frozen.
Theorem~\ref{thm:internalization}a appears not as a declining curve but as a learning
process with nothing to learn from.

The one failing seed at $s{=}4$ is itself governed by the theory. Its chain broke symmetry
the inverted way, step one empty and step two carrying $A$ ($\theta^{(1)}$ mass on $A$
about $0.06$, $\theta^{(2)}$ about $0.94$), so annealing removed the step that held the
solution and restarted from a measured needle mass of $1.7\times10^{-4}$ at $c{=}1$, a
climb Theorem~\ref{thm:frontier}b prices far beyond the phase-two budget. The theorem's
internalizability is the existence of an algorithm; a removal curriculum realizes it only
when the retained prefix keeps the needle mass, and when it does not, the failure reverts
to the visibility frontier. Curricula that anneal away the wrong part of the scaffold do
not merely slow internalization, they reset it.

\subsection{E4a: the frontier in a transformer, and two ways to destroy it}
\label{sec:e4a}

We replace the product-Bernoulli policy with a two-layer autoregressive transformer
($d_{\mathrm{model}}{=}64$) emitting the subset as 16 binary tokens, keeping task, verifier,
and group updates fixed (one change per rung). Three configurations, each run at ten seeds
with both arms, form a controlled triptych (takeoff: $p > 10^{-3}$).

\emph{Clean conditions confirm the frontier, quantitatively.} With credit assigned only to
the answering attempt (the rejection-sampling convention) and a strict verifier
($2^{-30}$ false-positive rate), the $c{=}64$ arm takes off in 10 of 10 seeds and the
$c{=}1$ arm in 7 of 10, later in all but one seed (median takeoff group 17 versus 927).
The seeds moreover upgrade replication into a measurement. The initial needle mass, computed
exactly as $\exp(\log \pi_{\theta_0}(A))$, spans three decades across seeds
($2.1\times10^{-7}$ to $2.6\times10^{-4}$, against the uniform $2^{-16}$): a transformer's
initialization is itself a biased base distribution, which is why
Theorem~\ref{thm:frontier} states the frontier in terms of the base policy's actual mass on
the target, and why that mass should be measured (it is one forward pass) rather than
assumed. Because silent groups produce exactly zero update under the group-relative rule,
the policy is frozen until its first success, and the theory predicts a geometric
first-success time with rate $n c\, p_0$. The 17 arms that succeeded within budget span
$n c\, p_0$ over 3.6 decades and give OLS slope $0.85 \pm 0.16$ for $\log T$ against
$\log 1/(n c\, p_0)$ (predicted $1$; $r = 0.80$); the rescaled waits $T \cdot n c\, p_0$
are consistent with $\mathrm{Exp}(1)$ (mean $1.20$; KS $D = 0.15$); and the three arms
that never succeeded are exactly the three whose predicted waits exceed the budget. After
the first success the climb is nearly immediate, takeoff lagging first success by $0$ to
$32$ groups (median $2.5$) in all ten seeds, as the climb bound's event-count term
predicts at these budgets.

\emph{Destruction mode 1: credit smearing.} Crediting all $c$ attempts with the episode
advantage, harmless in the tabular model where off-target samples cancel in expectation,
destroys internalization under function approximation with an adaptive optimizer: the
needle's within-episode signal is diluted to $1/c$ among junk directions whose step size
Adam then renormalizes. At ten seeds the dissociation is clean: visibility is intact
(8 of 10 seeds see true successes, at the same early groups as their clean counterparts),
but only 3 of 10 ever take off, with climb lags of $1$, $64$, and $290$ groups against
the clean configuration's median of $2.5$. Per-attempt credit is not an implementation
detail but a condition of the amplification theorem.

\emph{Destruction mode 2: verifier false positives.} With a verifier that passes wrong
answers at rate $2^{-10}$, false positives arrive at roughly $n c\, 2^{-10} \approx 4$ per
group, each a full-strength update toward a junk sequence. The ten seeds show the outcome
is a race set by $n c\, p_0$. At the lowest initial mass ($p_0 = 2.1\times10^{-7}$,
predicted wait $1141$ groups) the needle mass is actively crushed to numerical zero with
zero true successes ever observed, Corollary~\ref{cor:erasure} in its sharpest form: below
visibility, the reward channel's false-positive floor sets the erasure rate. Eight of ten
seeds, with predicted waits one to three orders of magnitude shorter, reach the needle
before erasure and take off despite the noise (in five of them the first success precedes
the first false positive, so the trajectory is identical to the clean run). A loose
verifier therefore destroys exactly the rare correct modes that RLVR is supposed to
amplify, and the rarer the mode, the lower the false-positive rate it survives. (At
$c{=}1$ the same noise drove an entropy collapse that landed on the needle itself in 2 of
10 seeds, identically in both loose-verifier configurations, whose $c{=}1$ arms are the
same program; reward noise acts as an unintended annealing schedule, an observation we
flag but do not lean on.)

\subsection{The dynamical internalization trap}
\label{sec:trap}

E1's successful arm exposes a phenomenon the theory implies but we did not design for. After
takeoff, $q_c$ saturates: every completion in the group is correct, all rewards equal $1$, and
the group-relative advantage, reward minus group mean, is identically zero. The outer loop's
signal dies. In consequence the needle probability stalls ($p \approx 0.17$ at the end of E1's
budget), and the \emph{direct} policy remains far from the solution,
$q_1 \approx 0.58$: dependency persists not because the direct class lacks capacity (here
$s = d \ge k$), but because the inference loop's success extinguishes the gradient that
internalization would need. This is Theorem~\ref{thm:visibility} applied at the top of the
landscape instead of the bottom, and it is the saturated-prompt, zero-advantage regime familiar
to GRPO practitioners, now visible as an internalization failure mode. Internalizing fully
requires either shrinking $c$ as accuracy rises (annealing the scaffold away, the curriculum of
\citet{deng2024stepwise} and \citet{internalization2026}) or rewarding budget-free success directly.

\section{Predictions for LLM training design}
\label{sec:predictions}

\textbf{P1, per-prompt feasibility.} With group size $n$ and deployed inference budget $c$,
prompts whose correct-mode mass satisfies $m_x \ll 1/n$ contribute no expected learning signal;
rollout allocation should scale like $\Delta^{-2}$, and raising $c$ (or the demonstration
quality that feeds self-verification) moves prompts across the line. Measurable on open models
by binning prompts by base pass rate against GRPO group size.

\textbf{P2, where entropy matters.} Entropy preservation is load-bearing exactly on prompts
below the visibility line, protecting modes the group cannot see; above the line it only slows
convergence. Predicts the location of diversity collapse \citep{diversitycollapse}.

\textbf{P3, distillation ladders.} Gains per STaR-style round follow the compounding recursion:
geometric in the sparse regime when $\rho c > 1$, with total cost dominated by round one, and
saturation at the recursion's fixed point rather than gradual exponential decay.

\textbf{P4, when CoT can be compiled into weights.} Internalization succeeds only for targets
within the direct class's effective degree; otherwise measured dependency
$D_{\mathrm{dep}}$ grows with training. And even inside the representable case, the dynamical
trap of Section~\ref{sec:trap} predicts that internalization stalls once training accuracy
saturates unless the budget is annealed.

\section{Discussion}
\label{sec:discussion}

The results formalize a two-timescale division of labor: a slow loop that can only integrate
coarse group statistics, and a fast loop whose within-rollout computation determines what those
statistics contain. The historical antecedent of this structure is the interaction of learning
and selection studied since \citet{hinton1987}, including the demonstration that its apparent
accelerations can be bookkeeping artifacts \citep{santos2015}; the present frame replaces that
debate's vocabulary with sample complexity, where the question is decidable.

Limitations. The canonical family is a minimal model: policies are product distributions, not
transformers, and inference is best-of-$c$ with in-context verification, not free-form
chain-of-thought. We regard the model as standing to post-training theory as the needle
functions stand to the theory of gradient methods: the place where the access model's limits are
exactly computable. The first transformer-scale instantiation of the frontier (E4a) is
reported above at ten seeds per configuration, including a quantitative check of the
waiting-time law, and the capacity-capped dichotomy is tested directly (E3); the
chain-of-thought variant with real scratchpad tokens (E4b) is left to future work. All four theorems are proved in the appendix; the climb
half of Theorem~\ref{thm:frontier}b is proved for the exact training rule used in the
experiments (answer-only credit, group-mean baseline, mean-normalized loss), and the
retention of Theorem~\ref{thm:compounding} is computed exactly for the exact-fit
distillation rule (Proposition~\ref{prop:retention}).

\appendix

\section{Proofs}
\label{app:proofs}

\subsection{Theorem 1 (Visibility) and Corollary 1 (Erasure)}

(a) Each group mean is an average of $n$ independent variables in $[0,1]$; Hoeffding's
inequality \citep{hoeffding1963} gives
$\Pr(|\bar r - \E \bar r| \ge \tau) \le 2 e^{-2 n \tau^2}$, and a union bound over the $M$
estimates yields simultaneous accuracy $\tau(n, M, \delta)$ with probability $1-\delta$. If all
estimates are $\tau$-accurate, any rule that selects the larger empirical value resolves every
true gap exceeding $2\tau$.

(b) Two candidates with Bernoulli reward means $q$ and $q + \Delta$ induce product
distributions on the $n$ rewards whose KL divergence is $n \,\mathrm{kl}(q, q+\Delta) =
O(n \Delta^2)$ for $q$ bounded away from $\{0,1\}$. By Le Cam's two-point method, any test with
error probability below $\delta$ requires $n \Delta^2 = \Omega(\log(1/\delta))$.

(Erasure.) The group misses the mode with probability $(1-m_x)^n \ge 1 - n m_x$; conditional on
missing, the group statistics are exactly those of the policy with the mode deleted, so the
update coincides with the all-failure update. Iterating, the mode's mass can only drift under
updates computed from data in which it never appears. \qed

\subsection{Theorem 2a (Lower bound)}

Let the prior over targets be uniform on $\mathcal{A} = \{A : |A| = k\}$,
$|\mathcal{A}| = \binom{d}{k}$. At $c=1$, $m=0$, a rollout at parameter $\theta$ returns a
Bernoulli reward of mean $\tfrac12 + \tfrac12 p_A(\theta)$ under target $A$. Compare the true
process $P_A$ with the null process $P_0$ in which every reward is a fair coin, and note that
under $P_0$ the learner's trajectory is independent of $A$. By the chain rule and change of
measure,
\[
\mathrm{KL}(P_A \,\|\, P_0)
\;\le\; \sum_{t=1}^{N} \E_{P_0}\big[\, \mathrm{kl}\big(\tfrac12 + \tfrac12 p_A(\theta_t),\,
\tfrac12\big) \big]
\;=\; O\Big( \E_{P_0} \sum_{t=1}^{N} p_A(\theta_t)^2 \Big).
\]
Averaging over the prior and exchanging sums, disjointness of the events $\{S = A\}$ gives, for
every $\theta$,
\[
\E_{A}\big[ p_A(\theta)^2 \big]
\;\le\; \frac{1}{|\mathcal{A}|} \Big( \sum_{A} p_A(\theta) \Big)^{2}
\;\le\; \frac{1}{|\mathcal{A}|},
\]
so the mutual information between the target and the learner's observations satisfies
$I(A; R_{1:N}) = O(N / |\mathcal{A}|)$. Identifying $A$ with probability $\tfrac12$ requires
$I = \Omega(\log |\mathcal{A}|)$ by Fano's inequality, whence
$N = \Omega(|\mathcal{A}| \log |\mathcal{A}|)$, and achieving $q_1 \ge \tfrac12 + \eps$ forces
$p_{\hat A}(\hat\theta) \ge 2\eps$, which identifies $A$ by disjointness ($2\eps$-alignment
with two distinct parities simultaneously is impossible once $2\eps > \tfrac12 \cdot$ the
collision bound). \qed

\subsection{Theorem 2b (Feasibility: visibility half, and the climb route)}

\emph{Visibility.} A budget-$c$ rollout succeeds with probability
$q_c(\theta) - \tfrac12 \ge \tfrac12 (1-(1-p)^c) - c 2^{-m}$. For $cp \le 1$ and
$m \ge \log_2(c/\eps')$ this is $\Theta(c p)$. A group of $n$ such rollouts therefore contains
at least one verified success with probability $1 - (1 - \Theta(cp))^{n} = \Theta(n c p)$ when
$ncp \le 1$; $\Theta(\log(1/\delta'))$ groups guarantee a success with probability $1-\delta'$
once $n c p \gtrsim \log(1/\delta')$. Below this product, by the argument of
Theorem~\ref{thm:visibility}b applied to the pair (current policy, any one-coordinate
perturbation), no update direction is resolvable: the learner is inside its neutrality radius.

\emph{Climb.} We prove the climb for the training rule used in all experiments, stated here
as assumptions. (A1) The policy is product-Bernoulli over coordinates with logits
$z \in \R^d$, $\theta_i = \sigma(z_i)$, initialized at $z = 0$, so
$p_0 = p(z_0) = 2^{-d}$ in the unbiased case and in general $p_0 = p(z_0)$. (A2) Each group
holds $n$ rollouts of $c$ attempts; credit goes only to the answering attempt; the loss is the
group \emph{mean} of $-\mathrm{adv} \cdot \log \pi$ (so each member's gradient carries weight
$1/n$), with group-mean baseline $\bar r$ and step size $\eta \le 1$. (A3)
$m \ge \log_2(3 c\, n\, N_{\mathrm{grp}} / \delta)$ and the external check satisfies
$V \ge \log_2(3 n N_{\mathrm{grp}}/\delta)$, so by a union bound, with probability
$1 - 2\delta/3$ no false pass occurs anywhere in the run; condition on this event throughout.

\emph{Step 1 (silent groups).} If a group contains no true success, every reward is $0$, every
advantage is $0$, and the update is exactly zero. Thus the logits form a pure jump process
driven by \emph{success-groups} only; there is no drift and no noise between them.

\emph{Step 2 (per-event drift and noise).} Condition on a success-group with $s \ge 1$
successes ($s = 1$ with conditional probability $1 - O(n c p)$ while $n c p \le 1$). A success
member's answer is $A$ itself (no false passes), so its contribution to the update is, for
$i \in A$: $\Delta z_i = \tfrac{\eta}{n}(1 - \bar r)(1 - \sigma(z_i))$, and for $i \notin A$:
$\Delta z_i = -\tfrac{\eta}{n}(1-\bar r)\,\sigma(z_i)$, both moving $p$ up. A failure member in
the same group carries advantage $-\bar r = -s/n$ and the score of its own junk answer
$S \ne A$; since $\E_{S \sim \pi}[\nabla_z \log \pi(S)] = 0$, these terms are mean-zero,
and each is bounded in magnitude by $\tfrac{\eta}{n}\cdot\tfrac{s}{n}$ per coordinate. Summing:
per success-event, for each $i \in A$,
\[
\E[\Delta z_i \mid \text{event}] \;\ge\; \tfrac{\eta}{n}\big(1 - \sigma(z_i)\big)\big(1 - ncp\big),
\qquad
|\Delta z_i - \E \Delta z_i| \;\le\; \tfrac{2\eta s}{n} \;=\; O\!\big(\tfrac{\eta}{n}\big),
\]
with the noise-to-drift ratio $O\big(cp/(1-\sigma(z_i))\big)$, which stays below $\tfrac12$
until $\sigma(z_i) \ge 1 - 2cp$, i.e.\ until coordinate $i$ is essentially learned. The
symmetric statement holds for $i \notin A$ with $\sigma$ and $1-\sigma$ exchanged.

\emph{Step 3 (events needed).} Reaching $p \ge \tfrac14$ suffices with
$z_i \ge \zeta := \ln(2d)$ for $i \in A$ and $z_i \le -\zeta$ for $i \notin A$ (then each of
the $d$ factors of $p$ is at least $e^{-\ln 2/d}$-close to $1$ up to normalization, giving
$p \ge \tfrac14$). Coordinate $i \in A$ moves at per-event rate
$\ge \tfrac{\eta}{2n}(1-\sigma(z_i))$, so the number of events to traverse $[0, \zeta]$ is at
most $\tfrac{2n}{\eta}\int_0^{\zeta} (1-\sigma(z))^{-1} dz \le \tfrac{2n}{\eta}(\zeta + e^{\zeta})
= O(nd/\eta)$. All coordinates advance \emph{in parallel} on the same events, so
$K = O(nd/\eta \cdot \log(d/\delta))$ events suffice for all $2d$ half-traversals
simultaneously; the $\log$ factor absorbs the Azuma--Hoeffding deviation of the mean-zero
noise, which is subordinate by the ratio bound of Step 2
($\text{noise over } K \text{ events} = O(\tfrac{\eta}{n}\sqrt{K \log(d/\delta)})$, smaller
than the drift total $\Omega(\tfrac{\eta}{n} K \cdot \min_i(1-\sigma))$ for every phase in
which $1 - \sigma \ge 2cp$).

\emph{Step 4 (waiting times, first groups dominate).} While at needle mass $p$, a group is a
success-group with probability $1 - (1 - \Theta(cp))^n = \Theta(ncp)$ (for $ncp \le 1$), so
the expected number of groups per event is $O(1/(ncp))$. The drift only increases $p$
(Step 2), so waiting times shorten along the run; splitting the $K$ events into phases in
which $p$ doubles, phase $j$ costs $O(K_j / (n c\, 2^{j} p_0))$ groups with $\sum_j K_j = K$,
a geometric series dominated by $j = 0$. Total:
\[
N_{\mathrm{grp}} \;=\; O\!\Big( \frac{d}{\eta\, c\, p_0}\, \log \tfrac{d}{\delta} \Big)
\quad\text{groups}
\qquad\Longleftrightarrow\qquad
N \;=\; O\!\Big( \frac{d\, n}{\eta\, c\, p_0}\, \log \tfrac{d}{\delta} \Big)
\quad\text{episodes},
\]
the $n$-linear episode count and the $n$-free group count being the two faces of the
$1/n$ credit dilution of (A2); this is exactly the law verified cell-by-cell in E2
(Section~\ref{sec:experiments}). Combining with the visibility gate (above) and the
identification step of Theorem~\ref{thm:frontier}a's converse gives the theorem with
$\widetilde O(\cdot)$ absorbing the logarithm and $1/\eta$. \qed

\subsection{Theorem 3 (Compounding)}

With acceptance by the budget-$c$ check, the probability that a round produces an accepted
trace per attempt is $1 - (1-p_t)^c$ up to the $c 2^{-m}$ verification error; fine-tuning
toward accepted traces moves the policy so that its next-round per-attempt success is the
accepted fraction scaled by the retention $\rho_t$, giving the recursion. For $p_t \ll 1/c$,
$1 - (1-p_t)^c = c p_t (1 + O(c p_t))$, so $p_{t+1} = \rho_t c p_t (1 + o(1))$: geometric
growth exactly when $\rho c > 1$, and $T = \lceil \log(p^*/p_0)/\log(\rho c)\rceil$ rounds to
reach $p^*$. Round $t$ needs $O(1/(c p_t))$ attempts to harvest an accepted trace, so total
cost $\sum_t O(1/(c p_t))$ is a geometric series dominated by $t = 0$. A fixed point
$p_\infty = \rho(p_\infty)(1 - (1-p_\infty)^c)$ exists whenever $\rho$ is continuous and
nonincreasing in the stored complexity, and the sequence converges monotonically to it. \qed

\medskip
The retention $\rho$ is abstract in the theorem; for one concrete and standard fine-tune rule
it can be computed exactly, which also substantiates the claim that $\rho$ decreases with the
complexity of what must be stored.

\begin{proposition}[Retention of exact-fit distillation]
\label{prop:retention}
Let round $t$ accept the first verified attempt of each successful rollout, and let the
fine-tune be maximum-likelihood refitting of the product-Bernoulli policy on $R$ accepted
traces. An accepted trace equals $A$ with purity
$\pi_t = p_t / \big(p_t + 2^{-m}(1 - p_t)\big)$, and accepted junk has coordinate marginals
$\tfrac12 + O(p_t)$. The fitted marginals are the empirical frequencies, so with probability
$1 - \delta$,
\[
p_{t+1} \;\ge\; \Big( \tfrac{1 + \pi_t}{2} \;-\; \sqrt{\tfrac{\ln(2d/\delta)}{2R}} \Big)^{d}.
\]
Consequently: (i) if $\pi_t \ge 1 - \alpha/d$ and $R \ge 2 d^2 \ln(2d/\delta) / \alpha^2$,
then $p_{t+1} \ge e^{-2\alpha}$, i.e.\ a single sufficiently pure round internalizes the
target outright; (ii) the purity requirement $\pi_t \ge 1 - \alpha/d$ is exactly
$2^{-m} \le \tfrac{\alpha\, p_t}{d}$, so the demonstration budget must satisfy
$m \ge \log_2\!\big(d / (\alpha\, p_t)\big)$: the verification strength required for retention
grows with both the ambient dimension (what must be stored) and the rarity of the skill; and
(iii) below that threshold, $\rho_t \le \exp(-d(1 - \pi_t)/2) $ decays exponentially in the
impurity times dimension, so the compounding condition $\rho_t\, c > 1$ fails for every
inference budget $c \le \exp(d (1-\pi_t)/2)$, which is the representational ceiling of
Theorem~\ref{thm:compounding} made quantitative.
\end{proposition}

\emph{Proof.} Purity: an attempt is an accepted needle with probability $p_t$ and an accepted
junk with probability at most $2^{-m}(1-p_t)$ (the junk must slip past $m$ demonstrations);
first-pass selection preserves the ratio. Junk that slips is distributed as the policy
conditioned on slipping, whose coordinate marginals are within $O(p_t)$ of the policy's own,
i.e.\ $\tfrac12 + O(p_t)$ near initialization. The empirical frequency of bit $i \in A$ among
$R$ accepted traces has mean $\pi_t + (1-\pi_t)(\tfrac12 + O(p_t)) \ge \tfrac{1+\pi_t}{2} -
O(p_t)$ and, by Hoeffding and a union bound over $2d$ marginal events, deviates by at most
$\sqrt{\ln(2d/\delta)/(2R)}$ simultaneously with probability $1-\delta$. The refit policy's
needle mass is the product of the $d$ per-coordinate factors, each bounded below as displayed
($i \notin A$ symmetric). For (i), $(1 - \alpha/d - \alpha/d)^d \ge e^{-2\alpha}$ once
$\alpha \le d/4$. For (iii), $((1+\pi)/2)^d = \exp(d \ln(1 - \tfrac{1-\pi}{2})) \le
\exp(-d(1-\pi)/2)$. \qed

\subsection{Theorem 4 (Internalization dichotomy)}

(a) Let $k > s$. Any direct attempt answers $\chi_S(x)$ with $|S| \le s < k = |A|$, so
$S \ne A$, the disagreement $\chi_{S \triangle A}$ is a nonempty parity, and
$\Pr_x(\chi_S(x) = \chi_A(x)) = \tfrac12$ exactly. Averaging over $S \sim \theta$ preserves the
identity, so $q_1(\theta) = \tfrac12$ for every $\theta$: no algorithm can move it. The chained
scratchpad composes two subsets, reaching $|S_1 \triangle S_2| \le 2s \ge k$, and
Theorem~\ref{thm:frontier}b applied to the chained class drives $q_c \ge 1 - \eps$; then
$D_{\mathrm{dep}} = q_c - q_1 \ge \tfrac12 - \eps$.

(b) Let $k \le s$. Train at budget $c$ by Theorem~\ref{thm:frontier}b; in the canonical model
the learned $\theta$ concentrates on $A$ itself, which the direct class contains, so
$q_1(\hat\theta) = \tfrac12 + \tfrac12 p(\hat\theta) \to 1$; in general models the transfer is
the progressive budget-annealing curriculum, constructed for this family by
\citet{internalization2026}, run after the frontier has been crossed. Either way the rollout
complexity is polynomial by Theorem~\ref{thm:frontier}b. \qed

\section*{Statements and Declarations}

\textbf{Funding.} No funding was received for conducting this study.

\textbf{Competing interests.} The author has no competing interests to
declare that are relevant to the content of this article.

\textbf{Data and code availability.} Full code and per-seed results
sufficient to reproduce every experiment are available from the author on request.

\end{document}